\documentclass{article} 
\usepackage{iclr2027_conference,times}
\usepackage{graphicx}
\usepackage{algorithm}
\usepackage{algpseudocode}
\usepackage{booktabs}
\usepackage{amssymb}
\usepackage{tabularx}
\usepackage{float}
\usepackage{wrapfig}
\usepackage{array}
\usepackage[table]{xcolor}

\usepackage{amsmath,amsfonts,bm}

\def\eqref#1{equation~\ref{#1}}

\def\1{\bm{1}}

\DeclareMathAlphabet{\mathsfit}{\encodingdefault}{\sfdefault}{m}{sl}
\SetMathAlphabet{\mathsfit}{bold}{\encodingdefault}{\sfdefault}{bx}{n}

\usepackage{hyperref}
\usepackage{url}

\title{GCSL from Pixels: Geometric Regularization for Navigable Visual Goal Spaces
}

\author{Hamid Mohammadi \& Kamal Gupta \thanks{This is just a preprint. Source files are not available now. Please forward your questions to hma126@sfu.ca.} \\
School of Engineering Science\\
Simon Fraser University \\
Burnaby, BC, Canada \\
\texttt{\{hma126,kamal\}@sfu.ca} \\
\And
Morteza Badali \\
School of Computing Science\\
Simon Fraser University \\
Burnaby, BC, Canada \\
\texttt{\{mba200\}@sfu.ca} \\
}

\iclrfinalcopy 
\begin{document}

\maketitle

\begin{abstract}
Goal-Conditioned Supervised Learning (GCSL) learns goal-reaching behavior through hindsight relabeling and self-imitation, without a reward function, value function, or expert demonstrations. We propose that its success in physical state spaces may depend on an assumption it never states, that the state/goal space carries the environment's factors in linearly decodable form. While low-dimensional states provide this for free, we find that a naively trained pixel encoder often fails to obtain linear decodability, and that this gap is fixable. Pretraining the image encoder with a reconstruction loss plus a geometric regularizer combining variance-covariance (VICReg) and an eigenvalue-based collapse penalty (EigenReg) restores linear decodability and reliable goal-reaching across four control environments. GCSL's relabeling objective stays unchanged, though reliable pixel performance also needs frequency-balanced hindsight sampling and horizon weighting in the actor loop. Two controlled comparisons isolate where the improvement comes from. Against end-to-end pixel GCSL, which fails outright with 0\% success across all four environments despite working reliably from physical state, our method reaches 94 to 100\% success. Against GCBC, a one-shot cloning variant without iterative self-improvement, we isolate the contribution of iteration alone. A further comparison against vanilla-VAE, Beta-VAE, VICReg-only, and EigenReg-only isolates the regularizer's own contribution. Finally, comparing linear against nonlinear decodability of the same representations tests whether linear recoverability is associated with goal-reaching in these environments, or recoverability of any kind is. These results give an empirical characterization of when GCSL's reward-free formulation extends from physical state spaces to pixels.
\end{abstract}

\section{Introduction}

Goal reaching is a core problem in sequential decision-making. Most progress has come through reinforcement learning, using value functions, Bellman backups, and distance-based rewards \citep{sutton1998reinforcement, mnih2015human}. Goal-Conditioned Supervised Learning (GCSL) \citep{ghosh2019learning} skips all of this. It relabels trajectories in hindsight, so each one becomes a positive example for whatever goal it reached. The policy retrains on this data, collects new trajectories, and repeats, with no reward function and no value function \citep{oh2018self}.

Visual goal reaching has stayed inside the RL framework. RIG \citep{nair2018visual} and Skew-Fit \citep{pong2019skew} train a variational encoder and use latent distance as a reward for off-policy RL. Recent work replaces the value function with a contrastive classifier \citep{eysenbach2022contrastive}, but the setup stays the same. A value function can work around a bad latent space. A purely supervised, imitation-based method cannot. Prior work has tried GCSL directly on pixels and found it fails without extra machinery \citep{mendonca2021discovering}. No one has tested whether this failure comes from the representation, or whether regularizing the encoder fixes it.

GCSL's success in physical state spaces may rest on an assumption it never states. The state and goal space may need position, angle, velocity, and similar factors in linearly decodable form, each recoverable by a linear map. GCSL imitates actions along relabeled trajectories and generalizes to new state-goal pairs by interpolating within the conditioning space \citep{alain2016understanding,bengio2013representation}. Linear decodability may be part of what makes that interpolation meaningful, letting the space behave like a coordinate system where moving toward a goal means progress. Physical state spaces give this for free. Pixels do not. Two similar frames can differ a lot in task progress. Two dissimilar frames can look nearly identical in what matters.

\begin{figure}[t]
\centering
\includegraphics[width=\textwidth]{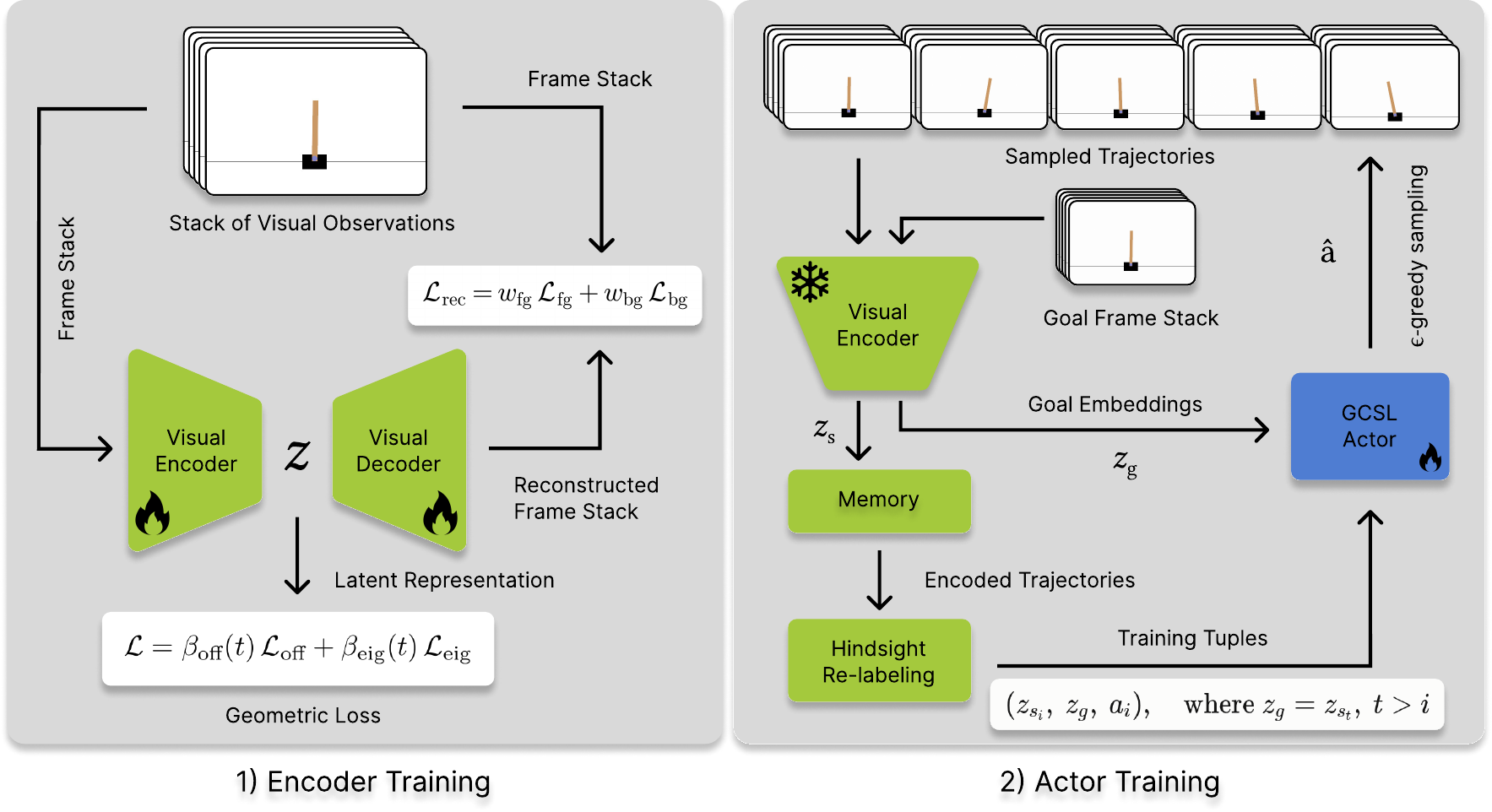}
\caption{Overview of the two-stage pipeline. In Step 1, the visual encoder trains on stacks of visual observations with a reconstruction loss and a geometric regularizer, producing the latent code $z$. The reconstruction loss weights motion-masked foreground and background terms $\mathcal{L}_{\mathrm{fg}}$ and $\mathcal{L}_{\mathrm{bg}}$ by $w_{\mathrm{fg}}$ and $w_{\mathrm{bg}}$. The geometric loss combines a covariance off-diagonal penalty $\mathcal{L}_{\mathrm{off}}$ and an eigenvalue collapse penalty $\mathcal{L}_{\mathrm{eig}}$, weighted by curriculum terms $\beta_{\mathrm{off}}(t)$ and $\beta_{\mathrm{eig}}(t)$. In Step 2, the frozen encoder embeds sampled trajectories and the goal frame stack into $z_s$ and $z_g$. Trajectory embeddings are stored in memory and relabeled in hindsight to form training tuples $(z_{s_i}, z_g, a_i)$, where $a_i$ is the action taken at $s_i$. These tuples train the GCSL actor, which outputs a predicted action $\hat{a}$ for the current state and goal. The actor uses $\hat{a}$ under $\epsilon$-greedy sampling to collect new trajectories.}
\label{fig:pipeline}
\end{figure}

We test this directly. We train an encoder end-to-end with the GCSL actor, using only the cross-entropy objective, with no reconstruction loss, no separate pretraining, and no regularization. This encoder fails to reliably reach goals in our tests. The fix is to decouple representation learning from policy learning. We pretrain the image encoder first, then freeze it before actor training, with a reconstruction loss plus a geometric regularizer. The regularizer combines VICReg \citep{bardes2021vicreg}, which discourages collapsed or entangled latent dimensions through an off-diagonal covariance penalty, with an eigenvalue-based collapse penalty we call EigenReg. EigenReg penalizes degenerate latent directions directly, independent of basis \citep{agrawal2022alpha,garrido2023rankme}. We pair this frozen encoder with GCSL's relabeling objective, plus frequency-balanced and horizon-weighted pair sampling \citep{schaul2015prioritized,andrychowicz2017hindsight}. Together, these restore reliable goal reaching across the four environments we test (Figure~\ref{fig:pipeline}).

Two controlled comparisons show where the improvement comes from. The first is against end-to-end pixel GCSL, which differs from our pipeline in pretraining, reconstruction, and regularization all at once. The second is against GCBC, a one-shot cloning variant on our regularized encoder that separates out the effect of iteration. We also compare against a vanilla VAE \citep{kingma2013auto}, a Beta-VAE \citep{higgins2017beta}, and VICReg or EigenReg alone, to see what each part of the regularizer contributes. Finally, we compare linear against nonlinear decodability of the same representations, to check whether linear recoverability tracks goal-reaching in these environments.

Our contributions are as follows.
\begin{itemize}
    \item GCSL fails when the encoder trains end-to-end with the actor, shaped only by hindsight relabeling, in the environments we test. This happens even though the same algorithm works well from physical state. Pixel observations don't appear to carry the structure GCSL needs on their own.
    \item The gap can be fixed at the representation level. Combined VICReg and EigenReg regularization recovers linear decodability and restores reliable goal reaching in these environments. GCSL's relabeling objective stays the same. Frequency-balanced sampling and horizon weighting in the actor loop are also needed.
    \item A comparison against end-to-end pixel GCSL suggests that GCSL's objective alone does not produce a usable pixel representation here. A separate comparison against GCBC separates out the effect of the iterative loop.
    \item We compare VICReg, EigenReg, and their combination against vanilla VAE and Beta-VAE on the same decodability metric. This shows each term's individual and joint contribution.
    \item We test linear versus nonlinear decodability of the learned representation. This points to whether a linear structure, rather than a broader gain in factor accessibility, tracks the success we observe.
\end{itemize}

\section{Related Work}
\label{sec:relwork}

\textbf{Goal-conditioned supervised learning.} GCSL \citep{ghosh2019learning} treats goal-reaching as supervised learning. Trajectories are relabeled in hindsight into training examples, and the resulting policy iterates without fitting a value function or reward model. This traces back to hindsight relabeling in Hindsight Experience Replay (HER) \citep{andrychowicz2017hindsight}. But GCSL drops the RL component entirely and treats the problem as pure imitation, with no value function to compensate for a poorly-behaved conditioning space. GCSL and its direct extensions \citep{yang2022rethinking, jurgenson2023goal} test this only in low-dimensional physical state spaces \citep{levine2020offline}. A closely related alternative, goal-conditioned behavioral cloning \citep{ding2019goal}, forgoes GCSL's iterative loop for one-shot cloning on goal-labeled data. We use it as a baseline to separate out the contribution of iteration (Section~3.9).

\textbf{Goal-conditioned reinforcement learning from pixels.} Visual goal-reaching has stayed almost entirely inside RL. RIG \citep{nair2018visual} trains a VAE over image observations and uses latent distance as a reward for off-policy RL. Skew-Fit \citep{pong2019skew} adds a goal-sampling distribution that targets under-visited regions of the latent space. Recent work replaces the value function with a contrastive classifier \citep{eysenbach2022contrastive}. Goal-conditioned imitation from pixels has also been studied outside this RL framing \citep{nair2022r3m, majumdar2023we, ma2022vip, parisi2022unsurprising}. Play-LMP \citep{lynch2020learning} learns a latent plan space from unsegmented visual play data and conditions on image goals at test time, but its latent space is learned jointly with the policy and evaluated behaviorally. It is never probed for decodability, leaving open whether it carries the linear structure we associate with GCSL's success. In this body of work, representation and policy are optimized jointly \citep{laskin2020curl}, and the RL objective can compensate for a poorly-behaved latent space. GCSL cannot do this, so we measure representation quality directly through linear probing rather than inferring it from downstream performance \citep{stooke2021decoupling}. We do not benchmark against RIG, Skew-Fit, or contrastive RL empirically for the same reason. A closed-loop comparison would test the value function's capacity to compensate, not the representation-decodability question this paper studies. Our baselines instead hold the algorithm family fixed, reward-free and hindsight-imitation based, and vary only the representation or the presence of iteration. This is the comparison our empirical characterization needs.

\textbf{Representation learning and disentanglement.} Our regularizer builds on VICReg \citep{bardes2021vicreg}, which discourages collapsed and entangled representations through explicit variance and covariance terms, without negative samples or a contrastive objective. Its covariance term traces back to Barlow Twins \citep{zbontar2021barlow}, which pushes the cross-correlation matrix toward the identity to reduce redundancy. We pair this with an eigenvalue-based collapse penalty we call EigenReg. Dimensional collapse happens when representations span a lower-dimensional subspace than the full embedding, diagnosable by near-zero covariance eigenvalues \citep{agrawal2022alpha, garrido2023rankme}. This differs from complete collapse in both contrastive and non-contrastive self-supervised learning \citep{jing2021understanding}, and relates to methods that regularize the covariance spectrum directly \citep{he2024preventing}. VICReg's off-diagonal penalty drives dimensions toward independence. Our spectral penalty instead targets degeneracy directly. It is invariant to basis and agnostic to whether the underlying factors are correlated. It also differs from two other spectral approaches. Whitening-based methods enforce the full covariance toward the identity through explicit eigendecomposition \citep{ermolov2021whitening}, discarding correlation structure entirely rather than tolerating it in non-degenerate directions. Orthogonality regularization typically constrains weight matrices rather than the representation's covariance directly \citep{he2024preventing}. EigenReg instead applies a one-sided floor only to small eigenvalues, leaving correlated but non-degenerate directions unpenalized. We also compare against Beta-VAE \citep{higgins2017beta}, which pursues disentanglement through a weighted KL penalty. Locatello et al.\ \citeyearpar{locatello2019challenging} show that unsupervised disentanglement is not identifiable without inductive biases or weak supervision. So we evaluate against a concrete downstream criterion instead, linear decodability of known factors, rather than disentanglement as an unsupervised property. We further compare linear against nonlinear decodability, a distinction the disentanglement literature does not typically make.

\section{Method}

\subsection{GCSL Preliminaries}

GCSL learns a goal-conditioned policy $\pi(a \mid s, g)$ through supervised learning on relabeled trajectories \citep{ghosh2019learning}. A trajectory $\tau = (s_0, a_0, s_1, a_1, \ldots, s_T)$ is collected under the current policy. Each state $s_t$ becomes a hindsight goal for every earlier state $s_i$ with $i < t$. The pair $(s_i, s_t, a_i)$ becomes a training example, since $a_i$ made progress toward $s_t$ by construction. The policy retrains by minimizing cross-entropy against $a_i$, then collects new trajectories and repeats, with no reward, value function, or Bellman backup. Our contribution centers on what $s$ and $g$ are, though the sampling changes to the actor loop in Section~3.6 are also needed in practice. Physical-state GCSL uses the environment's native state vector. Here, $s$ and $g$ come from a learned image encoder, and the paper's central question is what that encoder needs to satisfy.

\subsection{Visual Encoder}
We encode a history of $L$ (default 5) grayscale frames as a single-channel spatiotemporal volume of shape $(1, L, H, W)$. Five 3D convolutions process this volume, with channel widths 32, 64, 128, 256, and 512, kernel size 3, and stride $(1,2,2)$, preserving the temporal axis while halving spatial resolution at each layer \citep{tran2015learning}. Each convolution is followed by GroupNorm and GELU \citep{wu2018group, hendrycks2016gaussian}. The final volume is pooled to $(L,2,2)$, flattened, and mapped through two linear heads to a mean $\mu$ and log-variance $\log\sigma^2$ over a $D$-dimensional (default 512) latent space, with $\log\sigma^2$ clamped to $[-10,10]$. During training, we draw a sample $z = \mu + \sigma \odot \epsilon$, $\epsilon \sim \mathcal{N}(0,I)$, using the reparameterization trick \citep{kingma2013auto}. At evaluation we use $\mu$ directly. A symmetric decoder of five 3D transposed convolutions reconstructs the input from $z$, with a spatial upsampling stage before the first deconvolution and a final sigmoid. This architecture is identical across every encoder variant compared in this paper (Section~\ref{sec:env_compare}), and only the regularization on $\mu$ differs.

\subsection{Representation Regularization}
\label{subsec:repreg}

The encoder is trained with two loss terms.
\paragraph{Motion-weighted reconstruction} We split reconstruction error into foreground (moving) and background (static) pixels, using the frame-to-frame absolute difference $\Delta_t = |x_t - x_{t-1}|$ for $t = 1, \ldots, L-1$ in the input volume $x$, with $\Delta_0 \triangleq \Delta_1$ (frame $x_0$ has no predecessor). We normalize each sample against its own maximum motion, floor it to avoid amplifying noise, and threshold it at 30\% to give a foreground mask.
\begin{equation}
\Delta_{\max} = \max\left(\operatorname{amax}_{c,h,w}(\Delta),\ \epsilon_{\text{floor}}\right),
\quad
\hat{\Delta} = \frac{\Delta}{\Delta_{\max} + \epsilon},
\quad
M = \mathbb{1}\left[\hat{\Delta} > \tau\right]
\end{equation}
with $\epsilon_{\text{floor}} = 0.02$, $\tau = 0.3$. The reconstruction loss weights foreground and background separately.
\begin{equation}
\label{eq:rec}
\mathcal{L}_{\text{rec}} = w_{\text{fg}} \cdot
\frac{\sum M \odot |\hat{x} - x|}{\sum M} + w_{\text{bg}} \cdot
\frac{\sum (1 - M) \odot |\hat{x} - x|}{\sum (1 - M)}, \qquad
w_{\text{fg}} = 4.0,\ w_{\text{bg}} = 1.0
\end{equation}

\paragraph{Geometric regularization} We regularize the batch statistics of $\mu$ with two terms, both computed from the empirical covariance $\Sigma = \bar{\mu}^\top \bar{\mu} / (B-1)$ over a batch of size $B$, where $\bar{\mu} = \mu - \text{mean}(\mu, \text{dim}=0)$. The first term is VICReg's covariance penalty \citep{bardes2021vicreg}, which penalizes off-diagonal covariance and drives the encoder toward statistically independent dimensions. This aligns its axes with the environment's factors when those factors are independent, but penalizes genuine correlation when they are coupled. The second term, EigenReg, penalizes small eigenvalues of $\Sigma$ directly.
\begin{equation}
\label{eq:eigen}
\mathcal{L}_{\text{off}} = \frac{1}{D^2}\sum_{i \neq j}
\Sigma_{ij}^2,
\qquad
\mathcal{L}_{\text{eig}} = \frac{1}{D}\sum_{k=1}^{D} \max\left(0,\
\epsilon - \lambda_k(\Sigma)\right)^2
\end{equation}
Unlike $\mathcal{L}_{\text{off}}$, $\mathcal{L}_{\text{eig}}$ is basis-invariant, discouraging degenerate directions without penalizing correlation among dimensions that both carry genuine variance.

We combine the two terms with a curriculum instead of a fixed weighting. $\mathcal{L}_{\text{off}}$'s axis-alignment pressure dominates early, and $\mathcal{L}_{\text{eig}}$ takes over as the sole collapse guard later, once axes are aligned. For $E$ total epochs, at epoch $e$ with progress $t = e/(E-1) \in [0,1]$, the weights follow $\beta_{\text{off}}(t) = (1-t)w$ and $\beta_{\text{eig}}(t) = tw$. We implement VICReg's variance term but weight it at zero here, since $\mathcal{L}_{\text{eig}}$ already handles collapse prevention. The full objective combines all three terms.
\begin{equation}
\mathcal{L} = \mathcal{L}_{\text{rec}} + \beta_{\text{off}}(t)\,
\mathcal{L}_{\text{off}} + \beta_{\text{eig}}(t)\, \mathcal{L}_{\text{eig}}
\end{equation}
Algorithm~\ref{alg:encoder} (Appendix~\ref{app:algorithms}) gives the training loop.

\subsection{Measuring Linear Decodability}
\label{subsec:lindec}

For each ground-truth factor (position, angle, velocity, angular velocity, as applicable), we fit a separate Ridge regression \citep{mcdonald2009ridge} from $\mu$ to that factor, using an 80/20 train/test split, and report $R^2$ on the held-out split. This separates what the representation captures from what the policy does with it \citep{alain2016understanding}.

Frame stacks near a trajectory's start are front-padded by repeating the first frame. We exclude these when probing velocity and angular velocity, since they carry no genuine motion, and probe position and angle on the full sample set.

\subsection{Goal-Conditioned Actor}

The policy conditions on the current latent state $z_s$ and latent goal $z_g$, each passed through a fixed whitening transform (statistics from the encoder's training distribution) and a linear-LayerNorm-ReLU projection \citep{ba2016layer}. We concatenate the two $D$-dimensional vectors, pass them through four further linear-LayerNorm-ReLU blocks at width $2D$, and map them to per-action logits.

\subsection{Iterative Training Loop}
\label{subsec:actor_loop}

Training runs $N$ (default 10) outer iterations. In each iteration, the current policy collects trajectories, acting greedily except with probability $\epsilon$ \citep{sutton1998reinforcement}, annealed linearly from 1.0 to a floor of 0.1 over the first 5 iterations. New trajectories merge into a fixed 500-trajectory buffer through softmin-weighted retention, scored by minimum distance to the target goal embedding $z_g$ \citep{schaul2015prioritized}. Past capacity, we resample trajectories without replacement with probability $\propto \exp(-\text{score}/\tau)$, $\tau=0.1$, favoring closer trajectories while keeping diversity.

Hindsight $(s_i, g_i, a_i)$ triples pair each state with a goal $g_i$ drawn later in the same trajectory \citep{andrychowicz2017hindsight}, with horizon $h_i = t(g_i)-t(s_i)$, within a maximum lookahead. Rather than sample pairs uniformly, we upweight state and goal observations that fall in sparsely-populated bins.
\begin{equation}
w_{\text{state}}(i) = c_s\big[b(s_i)\big]^{-\alpha_{\text{state}}}, \qquad
w_{\text{goal}}(i) = c_g\big[b(g_i)\big]^{-\alpha_{\text{goal}}}
\end{equation}
where $b(\cdot)$ is the bin index and $c_s[\cdot]$, $c_g[\cdot]$ are per-bin counts, countering GCSL's tendency to over-represent common, easily-reached configurations. We also reweight by inverse horizon length to favor shorter paths.
\begin{equation}
w_{\text{horizon}}(i) = h_i^{-\alpha_{\text{horizon}}}, \qquad
w_i = \frac{w_{\text{state}}(i)\, w_{\text{goal}}(i)\, w_{\text{horizon}}(i)}
{\sum_j w_{\text{state}}(j)\, w_{\text{goal}}(j)\, w_{\text{horizon}}(j)}
\end{equation}
with $\alpha_{\text{state}} = \alpha_{\text{goal}} = 0.5$, $\alpha_{\text{horizon}} = 2.0$ in our main results. Algorithm~\ref{alg:actor} (Appendix~\ref{app:algorithms}) gives the complete loop.

\subsection{Data Collection}
\label{subsec:data_collection}

Encoder pretraining uses trajectories from states sampled uniformly at random across the environment's full valid range, not restricted to policy-reachable states, followed by a short window of random actions, rendered and JPEG-compressed (quality 98). Actor training and evaluation instead use on-policy rollouts (Section~\ref{subsec:actor_loop}) under $\epsilon$-greedy exploration.

\subsection{Goal Specification and Encoding}

We construct the goal by injecting a known target state and rendering forward from it. A static repeated rendering would misrepresent any goal with nonzero velocity, so where the environment has an available zero-force action, we step under it for $L-1$ steps after injection to generate consistent motion. This applies to Acrobot and MountainCar, whose target states carry nonzero angular velocity and velocity respectively. CartPole and FrozenLake have no such action, but their targets need none, since FrozenLake's goal tile has no velocity concept and our CartPole target has zero velocity by construction. A static repeated frame is therefore exact, not approximate, for both. This $L$-frame window is encoded like any other observation, using $\mu$ as $z_g$. The underlying state vector is only ever a construction tool. \textit{It is not itself an input to the policy or encoder anywhere in the pipeline}.

\subsection{Baselines}
\label{subsec:baselines}

Two families of controlled comparison hold all other pipeline components fixed. The first holds GCSL's actor-training procedure fixed and varies the representation it operates on. End-to-end pixel GCSL trains an encoder of the same architecture jointly with the actor, through the GCSL cross-entropy objective alone, with no reconstruction loss, no separate pretraining stage, and no regularization on the latent space. This baseline differs from our method in three respects at once, end-to-end instead of pretrained, no reconstruction instead of reconstruction, and unregularized instead of regularized, so it shows only that GCSL's objective alone fails in this setting, not that regularization specifically is the fix. GCBC separates that out. It holds our regularized encoder fixed instead, and replaces GCSL's iterative relabeling loop with a single batch containing the same total number of trajectories as full 10-iteration GCSL training, separating out the contribution of iteration.

The second family holds the encoder architecture and the motion-weighted reconstruction loss (Eq.~\ref{eq:rec}) fixed, and varies only the regularization term, isolating its contribution directly through the decodability metric rather than through closed-loop performance. Vanilla VAE uses reconstruction alone \citep{kingma2013auto}.
\begin{equation}
\mathcal{L}_{\text{vanilla}} = \mathcal{L}_{\text{rec}}
\end{equation}
Beta-VAE adds a weighted KL term against a standard normal prior \citep{higgins2017beta}, giving a combined loss with weight $\beta = 4$.
\begin{equation}
\mathcal{L}_{\text{KL}} = -\frac{1}{2}\sum_{d=1}^{D}
\left(1 + \log\sigma_d^2 - \mu_d^2 - \sigma_d^2\right), \qquad
\mathcal{L}_{\text{beta-VAE}} = \mathcal{L}_{\text{rec}} +
\beta \cdot \mathcal{L}_{\text{KL}}
\end{equation}
The remaining three vary $\mathcal{L}_{\text{off}}$ and $\mathcal{L}_{\text{eig}}$ (Section~\ref{subsec:repreg}) individually and combined. VICReg-only and EigenReg-only each use a fixed weight $\nu$ \citep{bardes2021vicreg}.
\begin{equation}
\mathcal{L}_{\text{VICReg}} = \mathcal{L}_{\text{rec}} +
\nu \cdot \mathcal{L}_{\text{off}}, \qquad
\mathcal{L}_{\text{EigenReg}} = \mathcal{L}_{\text{rec}} +
\nu \cdot \mathcal{L}_{\text{eig}}
\end{equation}
Our full method uses the curriculum $\beta_{\text{off}}(t)$, $\beta_{\text{eig}}(t)$.
\begin{equation}
\mathcal{L}_{\text{ours}} = \mathcal{L}_{\text{rec}} +
\beta_{\text{off}}(t) \cdot \mathcal{L}_{\text{off}} +
\beta_{\text{eig}}(t) \cdot \mathcal{L}_{\text{eig}}
\end{equation}
We evaluate all five on the linear-decodability metric of Section~\ref{subsec:lindec}.

\section{Experiments}

\subsection{Environments}

We evaluate on four control environments of increasing dynamical complexity, CartPole, FrozenLake, Acrobot, and MountainCar (Appendix~\ref{app:environments}), simulated with Gymnasium. The encoder and policy observe only rendered RGB frames during both training and evaluation, and never see the underlying state vector. The state vector is available at training time only to compute the frequency-balanced sampling weights of Section~\ref{subsec:actor_loop} (Eq.~5), and is never an input to the encoder or policy. FrozenLake and CartPole have low-dimensional, largely disentangled factors. Acrobot has coupled two-joint dynamics. MountainCar poses a hard exploration problem, since a random or greedy policy cannot reach the goal without first moving away from it to build momentum.

\subsection{Evaluation Protocol}

We evaluate at two levels. First, we probe the encoder directly, fitting a Ridge regression from $\mu$ to each ground-truth factor (position, angle, velocity, angular velocity, as applicable) for each environment. We report $R^2$ on a held-out split and use a static-control condition to rule out spurious correlation. Second, we evaluate the closed-loop pipeline, rolling out the trained actor for 100 episodes per environment against a fixed goal, and report success rate (reaching the goal at any point) and average episodic reward.

\subsection{Main Results on Goal-Reaching from Pixels}
\label{subsec:main_res}

Table~\ref{tab:main-results} reports closed-loop performance for our full pipeline across all four environments.

\begin{wraptable}[10]{r}{0.45\textwidth}
\vspace{-1.1\baselineskip}
\centering
\small
\caption{Closed-loop goal-reaching performance using our VICReg+EigenReg
encoder paired with GCSL, mean $\pm$ SE over 3 seeds.}
\label{tab:main-results}
\rowcolors{2}{white}{gray!12}
\begin{tabular}{@{}l>{\centering\arraybackslash}p{1.6cm}>{\centering\arraybackslash}p{1.9cm}@{}}
\toprule
Environment & Success rate (\% $\pm$ SE) & Avg. reward (mean $\pm$ SE) \\
\midrule
CartPole    & $94.4 \pm 5.7$ & $487.1 \pm 8.7$ \\
Acrobot     & $98.7 \pm 1.3$ & $-386.7 \pm 15.7$ \\
FrozenLake  & $100.0 \pm 0.0$ & $1.0 \pm 0.0$ \\
MountainCar & $100.0 \pm 0.0$ & $-548.7 \pm 19.2$ \\
\bottomrule
\end{tabular}
\end{wraptable}

Success rate and reward improve across all 10 iterations, for every environment and every seed (Appendix~\ref{app:iteration-curves}). CartPole and Acrobot improve gradually from the first iteration. FrozenLake and MountainCar stay near zero through iterations 5 and 6, then improve sharply, fitting with $\epsilon$ still being near its initial value during these early iterations. After that, annealing and accumulating relabeled data compound. MountainCar reaches its goal at evaluation despite no training rollout ever visiting that exact point. Appendix~\ref{app:directed-exploration} digs deeper into this.

\subsection{Isolating the Source of the Improvement}
Table~\ref{tab:gcsl-comparison} evaluates the two baselines from Section~\ref{subsec:baselines}. End-to-end pixel GCSL tests whether GCSL's objective alone can produce a usable pixel representation, and GCBC separates out the contribution of iteration. Section~\ref{sec:env_compare} separates out the regularizer. Both comparisons run over 3 seeds.

\begin{table}[h]
\centering
\caption{Closed-loop goal-reaching for end-to-end pixel GCSL (encoder
trained jointly with the actor, no reconstruction or regularization) and
for GCBC using our regularized encoder, mean $\pm$ SE over 3 seeds.}
\label{tab:gcsl-comparison}
\rowcolors{2}{gray!12}{white}
\begin{tabular}{l c c c c}
\toprule
& \multicolumn{2}{c}{End-to-end pixel GCSL} & \multicolumn{2}{c}{GCBC} \\
Environment & Success rate & Avg. reward & Success rate & Avg. reward \\
\midrule
CartPole    & $0.0 \pm 0.0$ & $137.4 \pm 27.8$ & $0.0 \pm 0.0$ & $81.7 \pm 6.5$ \\
Acrobot     & $0.0 \pm 0.0$ & $-500.0 \pm 0.0$ & $78.4 \pm 10.7$ & $-400.8 \pm 11.9$ \\
FrozenLake  & $0.0 \pm 0.0$ & $0.0 \pm 0.0$ & $0.0 \pm 0.0$ & $0.0 \pm 0.0$ \\
MountainCar & $0.0 \pm 0.0$ & $-1000.0 \pm 0.0$ & $12.2 \pm 7.4$ & $-973.4 \pm 24.8$ \\
\bottomrule
\end{tabular}
\end{table}

\subsection{Comparing Representation-Learning Methods}
\label{sec:env_compare}
Table~\ref{tab:repr-comparison} reports linear decodability at epoch 40 across representation-learning methods (full training curves in Appendix~\ref{app:decodability-curves}). Our method converges within 2 to 3 epochs and stays flat from there. Beta-VAE is the only method that gets worse with more training. Section~\ref{sec:abl-repr} compares linear against nonlinear decodability for the same representations. The table's third column adds each encoder's closed-loop GCSL success rate, checking whether the decodability gap tracks goal-reaching.

\begin{table}[h]
\centering
\caption{Linear decodability (avg.\ test R\textsuperscript{2}, Ridge probe) of static and dynamic factors, and closed-loop GCSL success rate (mean $\pm$ SE, averaged across all four environments and 3 seeds), across representation-learning methods at epoch 40. Static-factor R\textsuperscript{2} is averaged across all four environments. Dynamic-factor R\textsuperscript{2} is averaged across the three environments with a dynamic factor (CartPole, Acrobot, MountainCar), since FrozenLake's factors are grid coordinates with no velocity analogue. Encoder architecture and training data are held fixed across the five pretrained variants. The end-to-end encoder (top row) instead trains jointly with the GCSL actor on-policy, with no separate pretraining stage. We include it here to probe its representation directly, rather than only inferring it from closed-loop performance.}
\label{tab:repr-comparison}
\rowcolors{2}{white}{gray!12}
\begin{tabularx}{\textwidth}{l X X X}
\toprule
Method & Static factors ($R^2 \pm SE$) & Dynamic factors ($R^2 \pm SE$) & Success rate ($\% \pm SE$) \\
\midrule
End-to-End Encoder & $56.55 \pm 8.3$ & $3.5 \pm 0.8$ & $0.0 \pm 0.0$ \\
Vanilla VAE (reconstruction only) & $74.4 \pm 18.2$ & $63.9 \pm 16.4$ & $67.7 \pm 13.8$ \\
Beta-VAE & $48.2 \pm 16.4$ & $41.7 \pm 15.7$ & $0.0 \pm 0.0$ \\
VICReg (covariance only) & $86.7 \pm 7.3$ & $78.9 \pm 8.3$ & $73.5 \pm 8.8$ \\
EigenReg (eigenvalue only) & $75.7 \pm 13.7$ & $61.8 \pm 14.6$ & $65.1 \pm 15.6$ \\
VICReg + EigenReg (ours) & $93.3 \pm 5.7$ & $89.3 \pm 8.4$ & $98.3 \pm 1.3$ \\
\bottomrule
\end{tabularx}
\end{table}

The end-to-end encoder's own row closes a gap that was previously only inferential. Its 0\% closed-loop success (Table~\ref{tab:gcsl-comparison}) had been the only evidence that it fails to capture the environment's factors, and direct decodability measurement here is consistent with that failure being representational, rather than only a policy-learning failure. Probed directly, its dynamic-factor decodability collapses to 3.5. Even its static-factor decodability (56.55) trails every pretrained variant except Beta-VAE. The single largest jump in the table comes from adding a reconstruction loss at all, taking dynamic-factor decodability from 3.5 to 63.9 with no regularizer. Reconstruction alone gets partway there, with 67.7\% success, in line with its partial decodability (74.4). Beta-VAE drops to 0\%, the same as end-to-end pixel GCSL, despite using the same pretrain-then-freeze setup, so decoupling the encoder from the policy is not enough on its own. What the encoder is trained to preserve appears to matter. Only VICReg-only (73.5\%) beats vanilla VAE (67.7\%) in closed-loop success. EigenReg-only (65.1\%) does not, even though both improve decodability over reconstruction alone. Neither term is reliable on its own in these experiments. Combining them closes the gap to 98.3\%, matching the near-ceiling numbers in Table~\ref{tab:main-results}.

\section{Ablations}

This section reports the ablation that bears most directly on the paper's central empirical claim, run on all four environments. Appendix~\ref{app:ablations-extra} reports further ablations, including a second representation-level check and data-level and training-loop robustness checks run on Acrobot as a representative environment.

\subsection{Representation-Level Ablation}
\label{sec:abl-repr}

\paragraph{A1. Linear vs.\ nonlinear decodability.} A high linear-decodability score has two possible explanations. Our regularization could recover \emph{linearly} accessible structure specifically, or it could just improve representation quality in a way that happens to correlate with linear decodability. To tell these apart, we build a controlled representation with low linear but high nonlinear decodability by design (Appendix~\ref{app:sincos}), and run the full GCSL loop on it in place of our encoder, across all four environments. Table~\ref{tab:abl-linear-nonlinear} reflects this controlled representation, not our main method.

\begin{table}[h]
\centering
\caption{Linear (Ridge) vs.\ nonlinear (MLP) decodability of the controlled sin/cos representation, and closed-loop GCSL performance when this representation replaces our encoder, mean $\pm$ SE over 3 seeds. The final column repeats the success rate of our VICReg+EigenReg encoder from Table~\ref{tab:main-results} for direct comparison.}
\label{tab:abl-linear-nonlinear}
\rowcolors{3}{gray!12}{white}
\begin{tabular}{l c c c c c}
\toprule
& \multicolumn{2}{c}{Decodability} & \multicolumn{2}{c}{Goal Reaching} & Ours \\
Environment & Linear $R^2$ & Nonlinear $R^2$ & Success & Avg.\ reward & Success \\
\midrule
CartPole    & $43.8 \pm 8.7$ & $87.1 \pm 4.6$ & $0.0 \pm 0.0$    & $93.2 \pm 16.7$    & $94.4 \pm 5.7$  \\
Acrobot     & $54.3 \pm 5.3$ & $88.6 \pm 3.7$ & $48.0 \pm 17.3$ & $-385.0 \pm 20.1$  & $98.7 \pm 1.3$  \\
FrozenLake  & $64.7 \pm 5.7$ & $94.2 \pm 2.6$ & $100.0 \pm 0.0$    & $1.0 \pm 0$        & $100.0 \pm 0.0$ \\
MountainCar & $68.3 \pm 8.2$ & $93.1 \pm 2.1$ & $0.0 \pm 0.0$    & $-1000.0 \pm 0$    & $100.0 \pm 0.0$ \\
\bottomrule
\end{tabular}
\end{table}

Nonlinear $R^2$ stays high throughout (87 to 94), yet CartPole and MountainCar collapse to 0\% success. In these environments, high linear decodability tracks reliable GCSL in ways high nonlinear decodability alone does not, at least for larger, continuous state spaces. FrozenLake and Acrobot keep their success under the same change, but for two different reasons. FrozenLake's grid is small and fully discrete, an $8\times8$ space, and $\epsilon$-random exploration alone covers most of it during training. So the actor's relabeled data spans nearly the full space, regardless of representation geometry, a property of the environment's exploration difficulty rather than the representation. Acrobot's partial recovery (48\%) coincides with a property of the representation itself. Its factors are angles, and the sin/cos construction's periodic basis represents angles fairly naturally, unlike CartPole's Cartesian position or MountainCar's velocity. These are two separate explanations, and neither undermines the pattern we observe linking linear decodability to success, where nonlinear decodability alone does not appear to compensate.

\section{Limitations}

Our evaluation covers four simulated, low-dimensional, single-object control environments, with a static camera and no occlusion. Real robotic settings and cluttered or multi-object scenes remain untested, bounding what the current results support. Our evidence for an association between linear decodability and GCSL's success also rests on one controlled representation (Appendix~\ref{app:sincos}) and one regularizer family, VICReg with EigenReg. Ablation A1 separates linear from nonlinear decodability by construction, and closed-loop success tracks it in these environments. Further experiments on other architectures or regularizers would strengthen this characterization.

Encoder pretraining and the actor loop use pixels as input, but the sampling in Section~\ref{subsec:actor_loop} bins on the ground-truth state, not the latent code, information available in simulation but not always in the real world. We also evaluate against a single fixed goal per environment, not a goal distribution, leaving open how well this pattern extends to broader goal generalization. The hyperparameter $\alpha_{\text{horizon}}$ also differs by environment in our main results (Table~\ref{tab:hparams-actor}), pointing to some sensitivity our method does not resolve on its own. Finally, we do not benchmark empirically against RIG, Skew-Fit, or contrastive RL, for the reason given in Section~\ref{sec:relwork}. Their value function could compensate for a poor latent space, so we cannot claim our method beats the strongest existing pixel-based methods.

\section{Conclusion and Future Work}
\label{sec:conclusion}

We asked whether GCSL's reward-free formulation is associated with linear decodability of the environment's factors in the state and goal space. Across the four environments we test, we find that it is. A naively trained pixel encoder does not give this property on its own. A VICReg+EigenReg regularizer restores it, paired with GCSL's unchanged relabeling objective and frequency-balanced, horizon-weighted pair sampling, giving reliable goal-reaching across all four. Controlled comparisons point to this improvement coming from the encoder's training objective specifically, not just from decoupling it from the actor, and to the combination of VICReg and EigenReg rather than either term alone. A linear-versus-nonlinear comparison is consistent with the recovered structure being specifically linear in these cases.

Future work includes testing this characterization in richer domains with occlusion, multi-object scenes, or real robotic settings, across a broader range of encoder architectures and regularizers, and aligning the latent space with language, as in GRIF \citep{myers2023goal}, to specify goals through instructions rather than target images. Other directions include improving trajectory scoring and sampling for shorter paths, and characterizing how factor orthogonality interacts with covariance regularization's effect on decodability.

\section*{Reproducibility Statement}
Full training and evaluation code is included in the supplementary material. This covers encoder pretraining, actor training, and probing scripts for all four environments. Appendix~\ref{app:hparams} lists complete hyperparameters per environment. All reported closed-loop results (Tables~1, 2, 4) use $N=10$ outer GCSL iterations and a memory buffer of $K=500$ trajectories, uniformly across environments. All reported encoder results (Tables~3, 5, 6) use a $D=512$-dimensional latent space and $L=5$-frame history stacks, uniformly across environments. One sampling hyperparameter, $\alpha_{\text{horizon}}$, differs by environment in the reported configuration (Table~\ref{tab:hparams-actor}). We note this explicitly, rather than presenting it as uniform.

\section*{AI Use Statement}

We used generative AI tools to implement parts of the codebase supporting the methods in this paper. We did not use generative AI tools to generate synthetic datasets, develop theoretical models or conceptual frameworks, formulate or prove mathematical claims, propose or refine hypotheses, design or give feedback on research methodology or experiments, assist with translation, clean or reformat datasets, support qualitative or thematic data analysis, or interpret results. The authors performed all of these themselves.

We also used generative AI tools for brainstorming research directions, searching for and summarizing related work, editing code, and editing the manuscript text for clarity and readability. The authors reviewed and tested all AI-assisted code before use, and reviewed and edited all AI-assisted text for accuracy. We take responsibility for the final content of this work, including text, claims, and artifacts produced with the aid of generative AI.

\bibliography{iclr2027_conference}
\bibliographystyle{iclr2027_conference}

\appendix


\section{Training Algorithms}
\label{app:algorithms}

Algorithm~\ref{alg:encoder} details the encoder pretraining loop
described in Section~\ref{subsec:repreg}.
Algorithm~\ref{alg:actor} details the GCSL actor training loop on the
frozen encoder, described in Section~\ref{subsec:actor_loop}.

\begin{algorithm}[!h]
\caption{Encoder Training with Geometric Regularization}
\label{alg:encoder}
\begin{algorithmic}[1]
\State \textbf{Input:} dataset $\mathcal{D}$ of randomly-collected frame
stacks, epochs $E$, base regularization weight $w$
\For{$e = 1$ to $E$}
    \State $t \gets e / (E - 1)$
    \State $\beta_{\text{off}} \gets (1 - t)\, w$, \quad
           $\beta_{\text{eig}} \gets t\, w$
    \For{each batch $x \sim \mathcal{D}$}
        \State $\mu, \log\sigma^2 \gets \text{Encoder}(x)$
        \State $z \gets \mu + \sigma \odot \epsilon$, \quad
               $\epsilon \sim \mathcal{N}(0, I)$
        \State $\hat{x} \gets \text{Decoder}(z)$
        \State compute $\mathcal{L}_{\text{rec}}$
               (motion-weighted L1, Eq.~2)
        \State $\Sigma \gets$ batch covariance of $\mu$ \quad (Section~3.3)
        \State compute $\mathcal{L}_{\text{off}}$, $\mathcal{L}_{\text{eig}}$
               from $\Sigma$ \quad (Eq.~3)
        \State $\mathcal{L} \gets \mathcal{L}_{\text{rec}} +
               \beta_{\text{off}}\, \mathcal{L}_{\text{off}} +
               \beta_{\text{eig}}\, \mathcal{L}_{\text{eig}}$
        \State update Encoder, Decoder via $\nabla \mathcal{L}$
    \EndFor
\EndFor
\end{algorithmic}
\end{algorithm}

\begin{algorithm}[!h]
\caption{GCSL Actor Training on Frozen Encoder}
\label{alg:actor}
\begin{algorithmic}[1]
\State \textbf{Input:} frozen Encoder, target state $s^*$, outer
iterations $N$, memory capacity $K$
\State $z_g \gets \text{Encoder}(\text{rollout-from}(s^*))$
\State initialize actor $\pi_\theta$, memory buffer
       $\mathcal{M} \gets \emptyset$
\For{$n = 1$ to $N$}
    \State $\epsilon_n \gets$ anneal($n$)
           \Comment{$1.0 \to 0.1$ over first 5 iterations}
    \State collect trajectories $\{\tau\}$ under $\pi_\theta$ with
           $\epsilon_n$-greedy exploration
    \State merge $\{\tau\}$ into $\mathcal{M}$; if
           $|\mathcal{M}| > K$, resample by softmin retention
    \State construct hindsight triples $(s_i, g_i, a_i)$ from
           $\mathcal{M}$, with $g_i = s_t$, $t > i$
    \State compute pair weights
           $w_i \propto w_{\text{state}}(i)\, w_{\text{goal}}(i)\,
           w_{\text{horizon}}(i)$
    \For{10 epochs}
        \State sample batch $\{(s_i, g_i, a_i)\}$ according to $w_i$
        \State $z_{s_i}, z_{g_i} \gets
               \text{Encoder}(s_i), \text{Encoder}(g_i)$
        \State $\hat{a}_i \gets \pi_\theta(z_{s_i}, z_{g_i})$
        \State update $\pi_\theta$ via
               cross-entropy$(\hat{a}_i, a_i)$
    \EndFor
\EndFor
\end{algorithmic}
\end{algorithm}

\section{Hyperparameters}
\label{app:hparams}

Table~\ref{tab:hparams-encoder} lists the encoder pretraining
hyperparameters (Algorithm~\ref{alg:encoder}). Table~\ref{tab:hparams-actor}
lists the GCSL actor training hyperparameters (Algorithm~\ref{alg:actor}).
Both are uniform across environments except where noted. One setting is
environment-specific by design, the hindsight lookahead window
\texttt{MAX\_DEPTH}. Table~\ref{tab:hparams-maxdepth} gives this value
per environment. With $B=64$, $D=512$, $\Sigma$ has rank at most $63$.
So $449$ eigenvalues are zero by construction, and $\mathcal{L}_{\text{eig}}$
(Eq.~\ref{eq:eigen}) carries an unavoidable floor of $\approx
0.877\,\epsilon^2$. This is harmless. Our environments have at most four
ground-truth factors, far fewer than the $63$ directions $\Sigma$ can
still resolve.

\begin{table}[h]
\centering
\caption{Encoder pretraining hyperparameters, uniform across all four
environments unless noted.}
\label{tab:hparams-encoder}
\begin{tabularx}{\textwidth}{X r}
\toprule
Frame history length ($L$) & 5 \\
Input resolution & 256$\times$256 px \\
JPEG quality & 98 (85 for FrozenLake) \\
Latent dimensionality ($D$) & 512 \\
Encoder pretraining batch size ($B$) & 64 \\
Encoder pretraining dataset size & 10{,}000 random-state trajectories \\
Foreground/background weights ($w_{\text{fg}}, w_{\text{bg}}$) & 4.0, 1.0 \\
Motion threshold ($\tau$) & 0.3 \\
Motion-normalization floor ($\epsilon_{\text{floor}}$) & 0.02 \\
Eigenvalue floor ($\epsilon_{\text{eig}}$), Eq.~\ref{eq:eigen} & 1.0 \\
Curriculum base weight ($w$), ours only & 0.1 \\
Fixed regularization weight ($\nu$), VICReg-only \& EigenReg-only baselines & 1.0 \\
Training epochs & 40 \\
Learning rate & 1e-5 \\
\bottomrule
\end{tabularx}
\end{table}

\begin{table}[h]
\centering
\caption{GCSL actor training hyperparameters. Most are uniform across
environments; those noted are environment-specific by design.}
\label{tab:hparams-actor}
\begin{tabularx}{\textwidth}{l X}
\toprule
Outer iterations ($N$) & 10 \\
Trajectories collected per outer iteration & 500 \\
Memory buffer capacity ($K$) & 500 \\
$\epsilon$ schedule & $1.0 \to 0.1$, annealed over first 5 iterations \\
Softmin retention temperature ($\tau$) & 0.1 \\
Pair-sampling $\alpha_{\text{state}}$, $\alpha_{\text{goal}}$ & 0.5, 0.5 (uniform) \\
Pair-sampling $\alpha_{\text{horizon}}$ & 2.0 (1.0 for MountainCar) \\
Max.\ hindsight pairs per goal & 50 (CartPole, MountainCar); 20 (FrozenLake, Acrobot) \\
State/goal binning resolution ($n_{\text{bins}}$) & 10, for continuous-state environments (CartPole, Acrobot, MountainCar); exact per-tile counts for FrozenLake's 64 discrete states \\
State/goal binning domain & Ground-truth environment state, never the encoder's latent or an image; used only to set sampling weights, never as a model input \\
Hindsight lookahead window (\texttt{MAX\_DEPTH}) & Environment-specific, see Table~\ref{tab:hparams-maxdepth} \\
Actor optimizer & AdamW \\
Actor learning rate & $1\times10^{-4}$ \\
Actor batch size & 128 \\
Epochs per outer iteration & 10 \\
\bottomrule
\end{tabularx}
\end{table}

We bin the ground-truth state rather than the latent, to avoid a
curse-of-dimensionality problem. Uniform binning is intractable over
512 dimensions, but works over the 2 to 6 true state dimensions.
This shapes sampling weights only, never the encoder or policy input.
A latent- or image-derived binning scheme is left to future work.

\begin{table}[h]
\centering
\caption{Hindsight lookahead window, set per environment to match its
typical episode length.}
\label{tab:hparams-maxdepth}
\begin{tabular}{lc}
\toprule
Environment & \texttt{MAX\_DEPTH} \\
\midrule
CartPole    & 32 \\
Acrobot     & 500 \\
FrozenLake  & 64 \\
MountainCar & 1000 \\
\bottomrule
\end{tabular}
\end{table}

\section{Environment Details}
\label{app:environments}

\begin{figure*}[t]
\centering
\includegraphics[width=\textwidth]{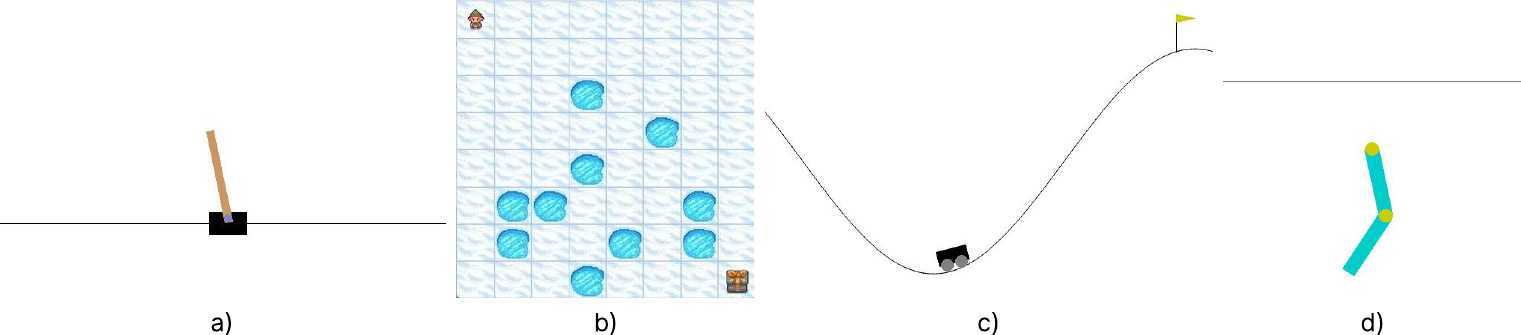}
\caption{The four control environments evaluated in this paper, observed
only as rendered pixels during training and evaluation. (a)
\textbf{CartPole}. Balance the pole upright by keeping cart position
$x \in [-2.4, 2.4]$ m and pole angle $\theta \in [-12^\circ, 12^\circ]$
within bounds. Velocities $\dot{x}$ and $\dot{\theta}$ are unbounded in
the observation space. (b) \textbf{FrozenLake}. Navigate an $8 \times 8$
discrete grid from a fixed start to a goal cell, avoiding holes. The
underlying factors are the agent's grid coordinates
$(x, y) \in \{0, \ldots, 7\}^2$. (c) \textbf{MountainCar}. Drive an
underpowered car up a valley to a target position. This requires the
agent to first move away from the goal to build momentum. Underlying
factors are car position $x \in [-1.2, 0.6]$ and velocity
$\dot{x} \in [-0.07, 0.07]$. (d) \textbf{Acrobot}. Swing the free end of
a two-link arm above a target height by actuating only the joint between
the links. Underlying factors are the two joint angles
$\theta_1, \theta_2 \in [-\pi, \pi]$ and angular velocities
$\dot{\theta}_1 \in [-4\pi, 4\pi]$, $\dot{\theta}_2 \in [-9\pi, 9\pi]$
rad/s.}
\label{fig:envs}
\end{figure*}

Figure~\ref{fig:envs} shows one rendered frame from each of the four
control environments evaluated in this paper, along with each
environment's goal, underlying factors, and factor ranges.

\section{Controlled Sin/Cos Representation}
\label{app:sincos}

The controlled representation used in Ablation A1
(Section~\ref{sec:abl-repr}) encodes each state's normalized coordinate
$x \in [0,1]$ as high-frequency sinusoids.
\begin{equation}
\phi(x) = \big[\sin(2^k \pi x),\ \cos(2^k \pi x)\big]_{k=0}^{K-1},
\end{equation}
A fixed, untrained random projection $W$ mixes these.
\begin{equation}
z = W\,\phi(x) + \eta,
\qquad \eta \sim \mathcal{N}(0, \sigma^2 I).
\end{equation}
At high frequency, $\phi$ is strongly non-monotonic. This defeats a
linear probe. It stays a fixed, smooth, deterministic function that a
nonlinear probe can learn directly. Noise $\eta$ prevents trivial
interpolation of a small number of distinct states. This gives the
linear/nonlinear dissociation by design, independent of any property
specific to our encoder.

\section{Decodability Training Curves}
\label{app:decodability-curves}
\begin{figure}[h]
\centering
\includegraphics[width=\textwidth]{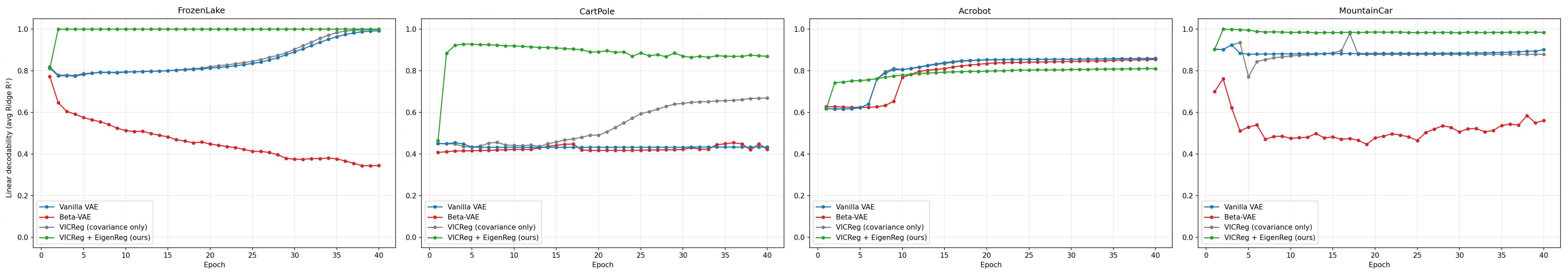}
\caption{Linear decodability (avg.\ Ridge $R^2$ on static factors) over
40 training epochs, across all four environments, for our
VICReg+EigenReg encoder against three alternatives.}
\label{fig:decodability-curves-all-envs}
\end{figure}

Figure~\ref{fig:decodability-curves-all-envs} shows static-factor
decodability across all 40 training epochs, not just the epoch-40
endpoint reported in Table~\ref{tab:repr-comparison}. Our method
converges within 2 to 3 epochs and stays flat after that. VICReg-only
climbs more slowly on FrozenLake and CartPole. It eventually catches up
to our plateau by epoch 40. On Acrobot, all four methods end up in a
similar range by epoch 15. Vanilla VAE tracks us closely on
MountainCar, but plateaus well below us on FrozenLake and CartPole.
Beta-VAE is the only method that gets worse over training instead of
converging. This shows most clearly on FrozenLake and MountainCar.

\section{Additional Ablations}
\label{app:ablations-extra}

This appendix reports one further representation-level ablation (A2), plus data-level and training-loop ablations (B1 to C3). These supplement Section~\ref{sec:abl-repr}'s central ablation (A1). A2 runs on all four environments, like A1. Unless noted otherwise, B1 to C3 run on Acrobot as a representative environment.

\subsection{Representation-Level Ablation}

\paragraph{A2. Motion-weighted reconstruction.} We replace the motion-weighted L1 loss with plain, unweighted L1. We hold the curriculum weight fixed at its main-result value and report decodability separately for static and dynamic factors. This isolates whether motion weighting specifically recovers dynamic factors, as claimed, rather than improving reconstruction quality overall.

\begin{table}[h]
\centering
\caption{Motion-weighted reconstruction substantially improves decodability
of dynamic factors, with a smaller gain on static factors, for our
VICReg+EigenReg encoder.}
\label{tab:abl-motion}
\begin{tabular}{l c c}
\toprule
Method & Avg.\ R\textsuperscript{2} (static) & Avg.\ R\textsuperscript{2} (dynamic) \\
\midrule
VICReg + EigenReg (no motion weighting) & 81.8 & 68.4 \\
VICReg + EigenReg (Motion-weighted)     & 93.3 & 89.3 \\
\bottomrule
\end{tabular}
\end{table}

\subsection{Data-Level Ablations}

\paragraph{B1. Input resolution.} We compare encoder training at
reduced input resolution and JPEG quality against our main-result
setting (256\,px, quality 98). We report decodability at each. This
isolates whether resolution, rather than latent capacity, is the main
lever for recovering dynamic factors. Table~\ref{tab:abl-resolution}
shows the reduced setting costs 14.6 points of static decodability, but
28.1 points of dynamic decodability. Resolution matters most for the
dynamic factors.

\begin{table}[!h]
\centering
\caption{Reduced input resolution and JPEG quality substantially degrade
decodability, particularly for dynamic factors.}
\label{tab:abl-resolution}
\begin{tabular}{lcc}
\toprule
Setting & Avg.\ $R^2$ (static) & Avg.\ $R^2$ (dynamic) \\
\midrule
Low resolution and quality (84px, Q85) & 78.7 & 61.2 \\
Main-result setting (256px, Q98) & 93.3 & 89.3 \\
\bottomrule
\end{tabular}
\end{table}

\paragraph{B2. Dataset size.} We train the encoder on subsets of the
random-collection dataset (10\%, 30\%, 100\% of trajectories) and
report decodability at each size. This shows how much state-space
coverage the regularization needs to work well.
Table~\ref{tab:abl-datasize} shows decodability rising with dataset
size. Most of the gain comes by 30\% of the data.

\begin{table}[!h]
\centering
\caption{Decodability improves with encoder training set size, with
diminishing returns beyond 30\% of the full dataset.}
\label{tab:abl-datasize}
\begin{tabular}{lccc}
\toprule
Fraction of full dataset & 10\% & 30\% & 100\% \\
\midrule
Avg.\ $R^2$ & 84.4 & 88.1 & 91.3 \\
\bottomrule
\end{tabular}
\end{table}

\paragraph{B3. Non-uniform state coverage.} Our main-result encoder
trains on data collected by sampling states uniformly at random across
the environment's full valid range. Here we instead train on data from
a narrower, imbalanced region of state space, and report the resulting
decodability. This tests whether uniform coverage during encoder
pretraining is necessary for the regularization to work, rather than an
arbitrary design choice. Table~\ref{tab:abl-imbalance} shows imbalanced
coverage fits its training region better. But it generalizes far worse
to held-out states (68.2 vs.\ 91.3 test $R^2$).

\begin{table}[h]
\centering
\caption{Imbalanced encoder training data yields higher train
decodability but substantially worse held-out generalization than
uniform coverage.}
\label{tab:abl-imbalance}
\begin{tabular}{lcc}
\toprule
& Avg.\ $R^2$ (train) & Avg.\ $R^2$ (test) \\
\midrule
Imbalanced coverage & 96.8 & 68.2 \\
Uniform coverage (ours) & 92.4 & 91.3 \\
\bottomrule
\end{tabular}
\end{table}

\subsection{Training-Loop Ablations}

\paragraph{C1. Memory buffer size.} We sweep the retention buffer
capacity (100, 200, 500, 1000 trajectories) and report closed-loop
success rate and reward. This shows how sensitive the
softmin-retention scheme is to buffer size. Table~\ref{tab:abl-memsize}
shows success jumping between 200 and 500 trajectories, then
plateauing. This is why we use $K = 500$.

\begin{table}[!h]
\centering
\caption{Goal-reaching success improves with memory buffer size,
plateauing beyond 500 trajectories.}
\label{tab:abl-memsize}
\begin{tabular}{lcccc}
\toprule
Buffer size & 100 & 200 & 500 & 1000 \\
\midrule
Success rate & 83.4\% & 83.7\% & 98.0\% & 98.4\% \\
\bottomrule
\end{tabular}
\end{table}

\paragraph{C2. Frequency-balanced sampling.} We disable the
inverse-frequency state and goal reweighting in the pair sampler, using
uniform sampling over all valid hindsight pairs instead. We report
closed-loop success rate to test whether this component contributes to
goal-reaching performance, as claimed. Table~\ref{tab:abl-freqsample}
shows that removing it collapses success from 98.4\% to 17.5\%.

\begin{table}[!h]
\centering
\caption{Frequency-balanced pair sampling appears necessary for reliable
goal-reaching in this setting; uniform sampling collapses success rate.}
\label{tab:abl-freqsample}
\begin{tabular}{lc}
\toprule
& Success rate \\
\midrule
Uniform pair sampling & 17.5\% \\
Frequency-balanced sampling (ours) & 98.4\% \\
\bottomrule
\end{tabular}
\end{table}

\paragraph{C3. Horizon weighting.} We sweep
$\alpha_{\text{horizon}} \in \{0, 0.5, 1.0, 2.0\}$ and report
closed-loop success rate at each value. This directly measures the
effect of this parameter, rather than relying on an unverified claim.
Table~\ref{tab:abl-horizon} shows success rising monotonically with the
exponent, from 18.0\% with no horizon weighting to 98.0\% at
$\alpha_{\text{horizon}} = 2.0$.

\begin{table}[!h]
\centering
\caption{Goal-reaching success rate increases sharply with
horizon-weighting exponent, consistent with its role in the sampling scheme.}
\label{tab:abl-horizon}
\begin{tabular}{lcccc}
\toprule
$\alpha_{\text{horizon}}$ & 0 & 0.5 & 1.0 & 2.0 \\
\midrule
Success rate & 18.0\% & 57.5\% & 61.7\% & 98.0\% \\
\bottomrule
\end{tabular}
\end{table}


\section{Per-Iteration Learning Curves}
\label{app:iteration-curves}

\begin{figure}[t]
\centering
\includegraphics[width=\textwidth]{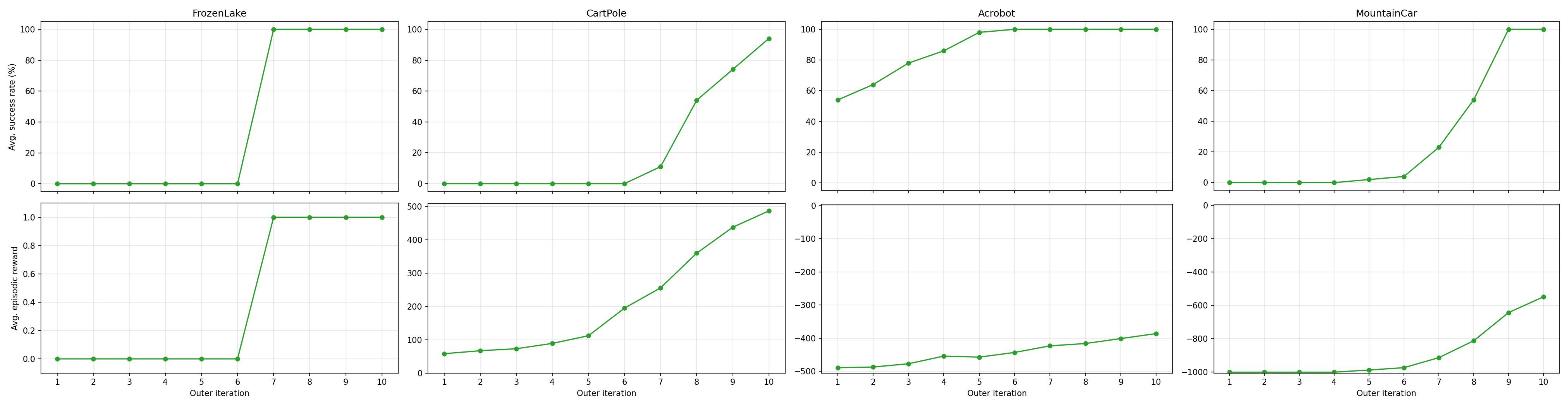}
\caption{Success rate (top row) and average episodic reward (bottom row)
across all 10 outer GCSL training iterations, for our VICReg+EigenReg
encoder, on each of the four environments. Reward scales differ by
environment. FrozenLake ranges from 0 to 1, CartPole from 0 to 500, and
Acrobot and MountainCar use negative rewards, where less negative is
better. So reward panels are not directly comparable across columns.
CartPole and Acrobot improve gradually from the first iteration.
FrozenLake and MountainCar remain near zero through iterations 5 to 6,
then improve sharply. This fits with $\epsilon$-greedy exploration
still being near its initial value of 1.0 during these early
iterations. After that, the annealing schedule and accumulating
relabeled data begin to compound.}
\label{fig:iteration-curves}
\end{figure}

Section~\ref{subsec:main_res} reports closed-loop goal-reaching
performance at the final (10th) outer training iteration.
Figure~\ref{fig:iteration-curves} shows the full trajectory across all
10 iterations, for both success rate and average episodic reward, on
each of the four environments.

\section{Directed Exploration in MountainCar and FrozenLake}
\label{app:directed-exploration}

MountainCar succeeds differently from the other three environments. It reaches the goal in every evaluation episode, yet never finishes in under 200 steps. Reward variance is far higher (min $-968$, max $-316$). A balanced action distribution rules out a degenerate shortcut.

Its fixed evaluation target is a single point in a continuous two-dimensional state space. No training rollout ever visits that exact point. So no hindsight-relabeled training pair is ever literally conditioned on it. The policy's reliable goal-reaching at evaluation time is therefore best explained by generalization. It generalizes from nearby, non-identical states encountered during training, through proximity in the learned latent space, rather than direct exposure to the literal goal.

\begin{figure}[t]
\centering
\includegraphics[width=\textwidth]{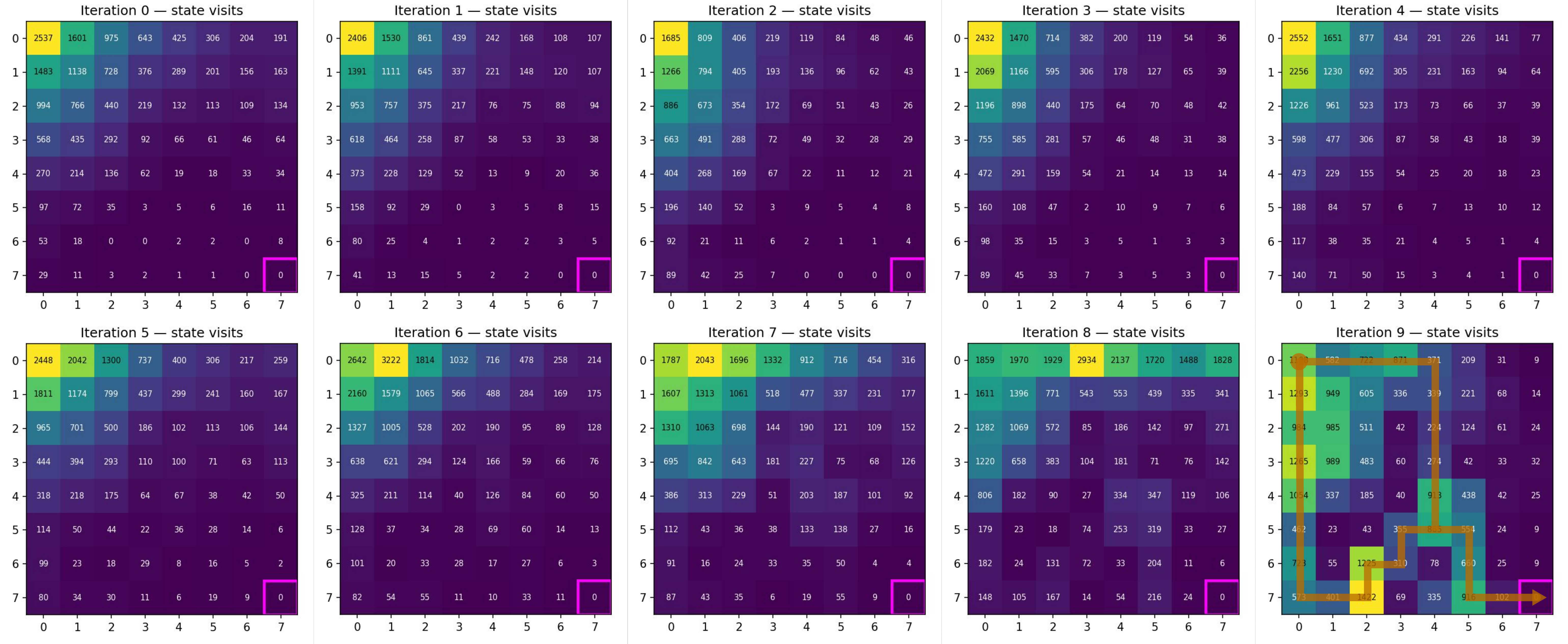}
\caption{State-visitation counts across all 10 GCSL training iterations
on FrozenLake, with goal-reaching deliberately excluded from every
hindsight-relabeled training pair. The overlaid line on Iteration 9
marks an example trajectory taken by the policy during this iteration's
rollouts. It shows route-like structure through the lower-left region
of the grid, skirting the nearby hole cluster. This shows that GCSL's
relabeling and pair-weighting mechanics can produce coherent,
route-like exploration structure in the latent space, even when the
algorithm has never observed a successful goal-reaching trajectory
during training.}
\label{fig:frozenlake-heatmap-blocked}
\end{figure}

FrozenLake's discrete grid lets us build a controlled, directly visualizable version of this same phenomenon. We collect FrozenLake trajectories as in our main results, but explicitly exclude the goal cell from every hindsight-relabeled training pair. Unlike MountainCar's continuous-space near-miss, this exclusion is not a structural inevitability. It is a deliberate removal. It ensures the actor never receives a supervised training signal for the goal state at any point in training, even though the environment itself is unrestricted and the goal tile remains physically enterable during rollouts. Figure~\ref{fig:frozenlake-heatmap-blocked} shows the resulting state-visitation pattern across all 10 training iterations. Despite the complete absence of goal-reaching supervision, visitation develops transient, non-monotonic structure rather than staying uniform. Iterations 5 to 8 show concentration along the top row of the grid. Iteration 9 shows a shift toward the lower-left region, tracing a route-like path that skirts the hole cluster near the start without extending to the goal itself, which stays at zero visitation throughout. We read this as evidence that GCSL's relabeling and pair-weighting mechanics alone can produce structured, if unstable, exploration behavior purely from latent-space proximity, independent of ever observing task success. It also suggests that MountainCar's reliable but inefficient goal-reaching reflects the same underlying generalization mechanism, operating in a continuous setting.

\end{document}